\documentclass[letterpaper]{article}
\usepackage[preprint]{aaai2027}
\usepackage[hyphens]{url}
\usepackage{graphicx}
\usepackage{natbib}
\usepackage{caption}
\usepackage{amsmath,amsfonts}
\usepackage{booktabs}

\title{GPDNet: Bidirectional Joint-Muscle Alignment via Discrete Global Priors and Prior-Guided Residualization}
\author{
    Tengwei Li\textsuperscript{\rm 1,\rm 2},
    Pengfei Ren\textsuperscript{\rm 3}\corresponding,
    Chu Tang\textsuperscript{\rm 2},
    Zhou Xue\textsuperscript{\rm 2}\corresponding
}
\affiliations{
    \textsuperscript{\rm 1}Beihang University\\
    \textsuperscript{\rm 2}Pixel Field Pte. Ltd.\\
    \textsuperscript{\rm 3}Beijing University of Posts and Telecommunications\\
    litengwei2004@gmail.com, rpf@bupt.edu.cn, chutang1022@gmail.com, xuezhou08@gmail.com
}
 
\begin{document}
\maketitle

\begin{abstract}
Similar poses can accompany different muscle activations, and sparse surface electromyography (EMG) measurements leave whole-body motion underdetermined. We introduce the Global-Prior Decomposition Network (GPDNet) to predict muscle activity from motion and motion from muscle activity. The key idea is to use patterns shared across movements as a reference while leaving the timing and amplitude of each repetition to the temporal predictor. A vector-quantized autoencoder learns shared prototypes from paired motion and EMG clips. At inference, GPDNet retrieves a clip-level reference from the observed modality alone. The predictor subtracts the aligned reference from frame-level features to model departures from the shared pattern, then uses a learned correction to restore global context. We evaluate three temporal backbones on Muscles in Action (whole-body joint positions) and Gait120 (leg angles). When both training stages exclude the test participants or exercises, adding GPDNet to the same backbones lowers error in 21 of 24 comparisons. For example, when predicting muscle activity for unseen participants on Muscles in Action, adding GPDNet to a convolutional Transformer reduces prediction error by 11.0\%.
\end{abstract}

\begin{links}
    \link{Repository}{https://github.com/yizhitutuqiu/GPDNet}
\end{links}

\section{Introduction}
Understanding how muscle activity and body motion relate to each other is central to many embodied intelligence and healthcare applications. Surface electromyography (EMG) records electrical activity produced by muscle groups, while 3D human kinematics describes the visible motion of joints and body segments. Connecting these two signals enables two complementary capabilities: estimating hidden muscle activation from observed motion, which is useful for rehabilitation assessment, sports biomechanics, ergonomics, and digital human analysis; and inferring motion or motor intent from EMG, which supports wearable interfaces, prosthetic or exoskeleton control \cite{xiong2021emgreview}, and interaction in settings where vision is unreliable or unavailable. We refer to these two directions as \emph{Pose2EMG} and \emph{EMG2Pose}, respectively. Joint trajectories describe how the body moves, whereas surface electrodes record activation in only a subset of muscles. Even for similar movements, the recorded activation can vary with force production and fatigue. Visible motion therefore does not uniquely determine muscle activity, and signals from the recorded muscles alone cannot determine how the rest of the body moves.

\begin{figure}[t]
\centering
\includegraphics[width=\linewidth]{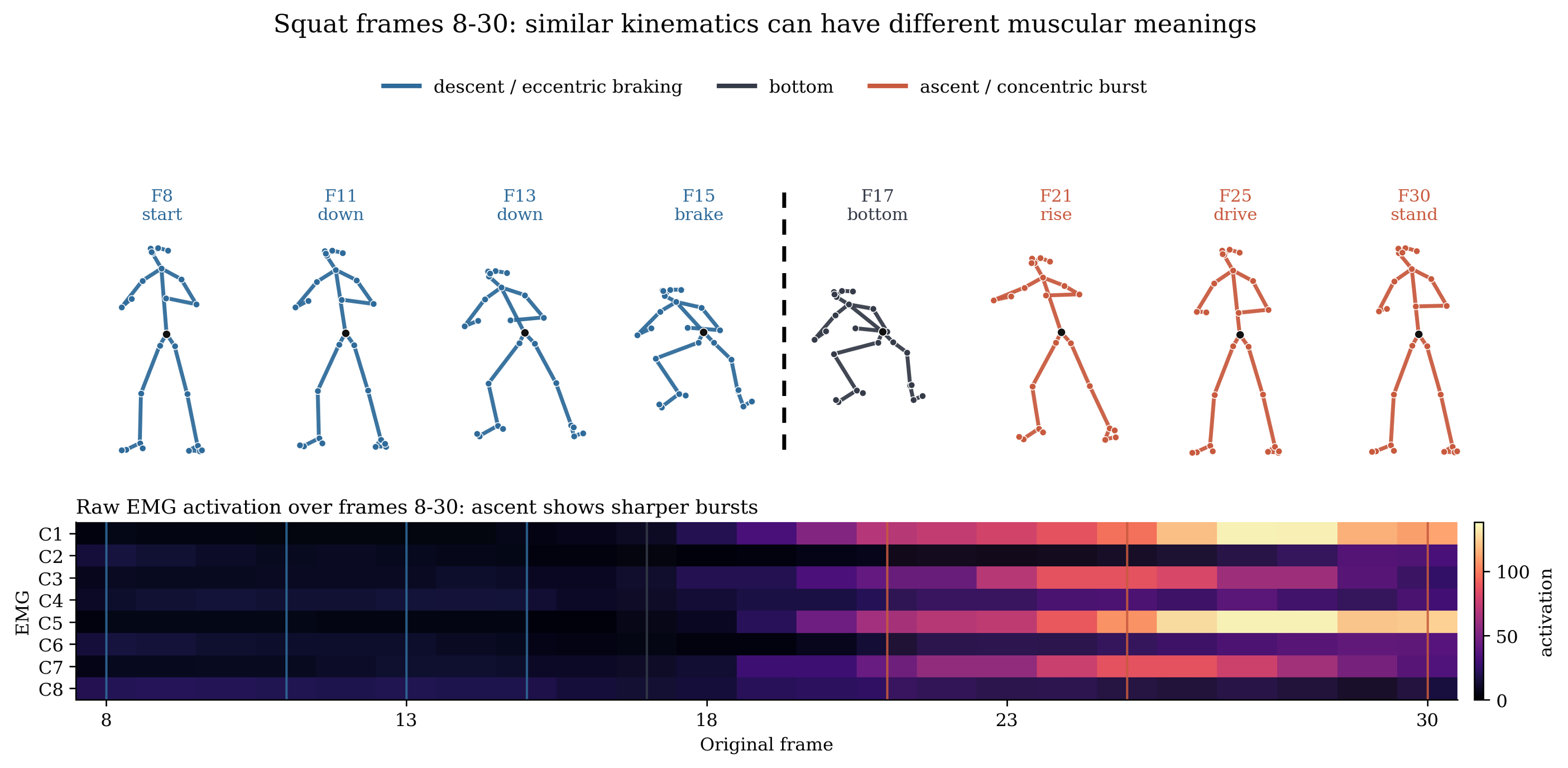}
\caption{Squat phases: similar joint configurations can accompany different patterns of muscle activation.}
\label{fig:squat_teaser}
\end{figure}

This ambiguity arises even within a single exercise. During a squat, the body passes through similar joint configurations on the way down and up, but the muscles brake the descent and drive the ascent \cite{chiquier2023mia}. In the clip in Figure~\ref{fig:squat_teaser}, the ascent has sharper EMG bursts. When similar inputs admit different responses, direct regression risks averaging those responses rather than recovering the one appropriate to the current phase. The convolutional Transformer (ConvTrans) released with Muscles in Action (MIA) \cite{chiquier2023mia} illustrates why phase-specific errors matter: in the held-out example in Figure~\ref{fig:qualitative_comparison}, the hips drop as the knees bend, but ConvTrans predicts legs that remain nearly straight through this part of the movement.

The relation between surface EMG and 3D kinematics is not a frame-wise mapping. Muscle electrical activity can precede measurable tension \cite{cavanagh1979delay}, so an instantaneous EMG value must be interpreted in the context of the movement. Likewise, one frame of a squat does not tell us whether the person is rising or lowering; the preceding frames help distinguish the two. The observations are also incomplete: shifting a surface electrode changes the recorded signal \cite{young2011shift}, and a joint trajectory captures motion but not the forces that produced it. The direction of motion across successive frames can therefore help resolve an ambiguity that remains when joint configurations are matched frame by frame.

Both signals nevertheless contain structure that recurs across clips. Skeletal geometry constrains joint motion, and groups of muscles show coordinated activation patterns during movements such as squats \cite{kenville2024squats}. These regularities provide context for interpreting an ambiguous frame, while the timing and amplitude of a particular movement must still come from the observed sequence. A useful clip-level reference should therefore preserve what similar movements have in common without imposing the same activation profile on every repetition.

We propose the \emph{Global-Prior Decomposition Network} (GPDNet), which uses a shared EMG--pose prior to decompose bidirectional prediction into global action-level context and local sample-specific dynamics. The first stage learns this prior with a \emph{Joint-Muscle Prototypical Vector-Quantized Variational Autoencoder} (VQ-VAE): paired EMG and pose clips are mapped to a shared discrete prototype space, so the resulting tokens summarize recurring cross-modal relationships, including neuromuscular regularities in EMG and kinematic structure in pose, while filtering out part of the subject-specific and noisy variation. This prototype reference can be inferred from either observed modality without extra supervision and provides a stable global anchor for predicting the missing one. The second stage introduces \emph{Discrete-Prior Frequency Decomposition} (DPFD), a residual fusion mechanism between discrete prior prototypes and continuous temporal features. The discrete prior provides a reference for coarse action-phase structure, while the continuous encoder models frame-level departures from that reference. A shared correction restores global context before prediction.

We evaluate GPDNet with three temporal backbones (ConvTrans, BiLSTM, and FConv) on MIA and Gait120. When only the predictor excludes the target group, GPDNet lowers error in all 24 out-of-distribution (OOD) comparisons. Under strict OOD, where both stages exclude the held-out people or exercises, error falls in 21 of 24 comparisons. On MIA, GPDNet reduces ConvTrans's error in predicting muscle activity for unseen people by 11.0\%. In the reverse direction on Gait120, GPDNet reduces BiLSTM's leg-angle prediction error on unseen exercises from $12.21^\circ$ to $11.83^\circ$. Ablations further show that the improvement depends on both the learned structured reference and DPFD's residual use of it: random or zero-codebook controls degrade OOD generalization, while direct prior bias and FiLM modulation variants are weaker than the final residualization design.

Our contributions are summarized as follows:
\begin{itemize}
    \item We frame bidirectional joint-muscle alignment as prior-guided ambiguity reduction and show that paired prototype learning can provide a clip-level reference for predicting one modality from the other.
    \item We introduce a \emph{Joint-Muscle Prototypical VQ-VAE} for learning shared prototypes from paired observations and \emph{Discrete-Prior Frequency Decomposition} (DPFD), a frequency-motivated residualization design that uses the prior as a reference for subtracting globally stable, prior-explainable structure from continuous dynamics.
    \item We integrate these components into \emph{GPDNet}. Across MIA and Gait120, GPDNet improves prediction in both directions across all three temporal backbones. The gains are most consistent on held-out people and exercises.
\end{itemize}

Figure~\ref{fig:main_pipeline} shows the shared pretrained reference and the separate Pose2EMG and EMG2Pose predictors.

\section{Related Work}
\subsection{Bidirectional Joint-Muscle Modeling}
TraHGR classifies hand gestures from surface EMG \cite{zabihi2023trahgr}, while the emg2pose benchmark evaluates continuous hand pose estimation from wrist EMG \cite{salter2024emg2pose}. MIA predicts continuous motion and muscle activity in both directions \cite{chiquier2023mia}. Its ConvTrans predictor combines local convolutions with a temporal Transformer \cite{vaswani2017attention}. Muscles in Time uses a biomechanical simulator to derive muscle activation targets from motion capture. Its authors also evaluate motion-to-muscle prediction on recorded MIA clips \cite{schneider2024mint}. HDyS learns a shared space for kinematics and dynamics across datasets, bringing joint torques and muscle activity into the same framework, and evaluates EMG prediction on MIA \cite{liu2025hdys}. In GPDNet, either modality can provide a prototype reference for the other. The predictor subtracts the reference to expose variation across frames.

\subsection{Discrete Representation Learning}
Vector quantization maps continuous latent vectors to learned prototypes \cite{oord2017vqvae}. Codebooks support image, music, video, and text-to-image generation \cite{razavi2019vqvae2,dhariwal2020jukebox,yan2021videovqvae,ramesh2021dalle}. In human motion, continuous models capture plausible trajectories and poses \cite{habibie2017motionvae,tiwari2022posendf}. EDGE generates dance by diffusion conditioned on music features \cite{tseng2023edge}, whereas Bailando represents dance with discrete codes \cite{siyao2022bailando}. Discrete motion representations also support text-to-motion synthesis \cite{zhang2023t2mgpt,jiang2023motiongpt,guo2024momask}. Related work studies motion representations for interaction and control \cite{liang2024intergen,merel2020catchcarry}. UniCodebook combines discrete 2D--3D pose priors with continuous features through spatial attention \cite{chen2025unicodebook}. GPDNet instead learns its reference from paired motion and EMG, then uses it to separate recurring movement patterns from deviations within an individual clip.
 \section{Methodology}
\begin{figure}[t]
\centering
\includegraphics[width=\linewidth]{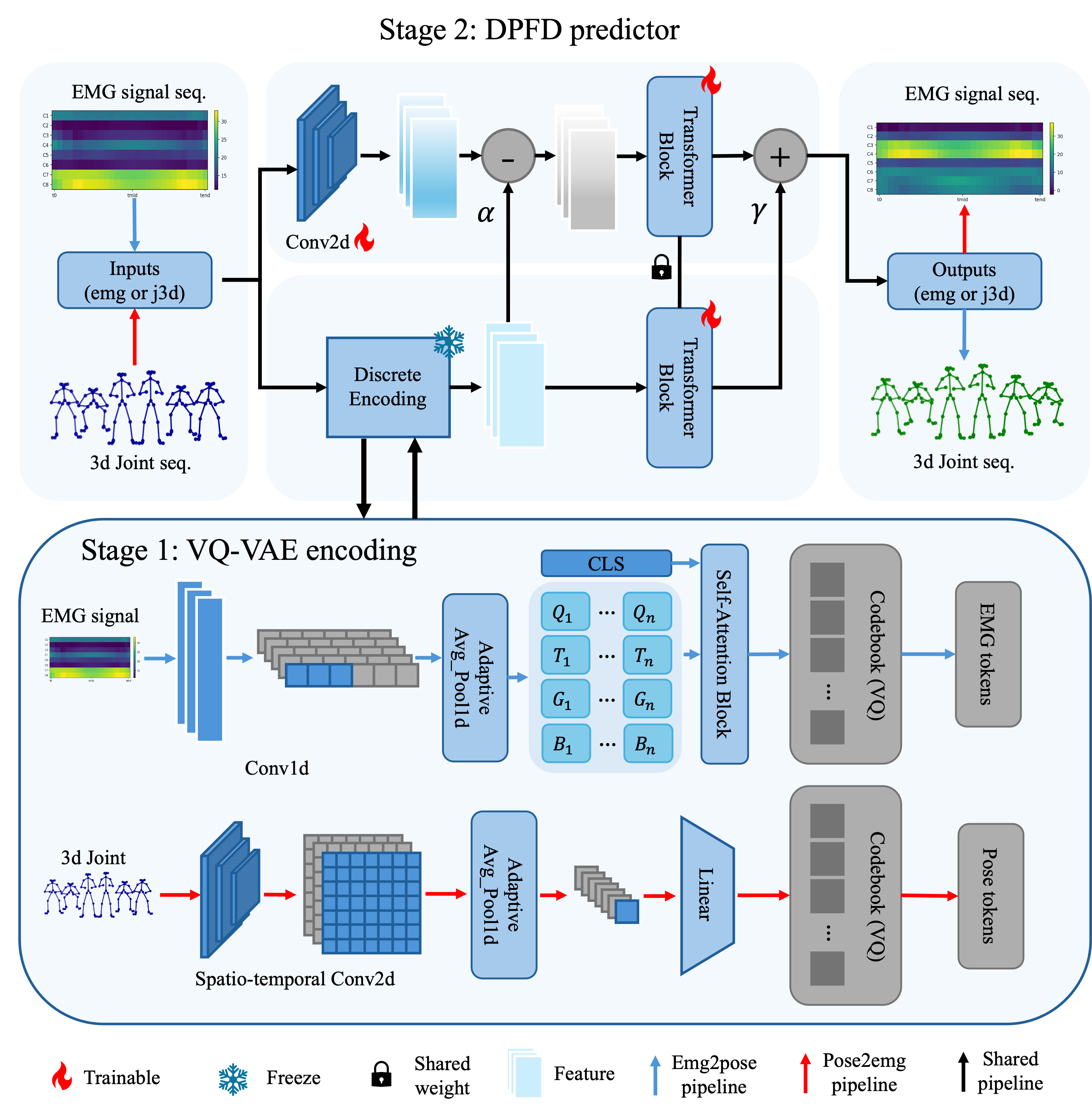}
\caption{GPDNet. The pretrained input-side encoder (snowflake) supplies prototype tokens to DPFD inside the trainable directional predictor (flame). Both directions use this architecture with separate predictors.}
\label{fig:main_pipeline}
\end{figure}

GPDNet first learns a joint-muscle reference from paired sequences, then uses that reference inside the temporal predictor (Figure~\ref{fig:main_pipeline}). Both directions use the same reference-learning framework and DPFD architecture, with separately trained directional predictors. At inference, the reference encoder and predictor both take the observed signal as input.

\subsection{Problem Setup}
Let $\mathbf{X}$ denote motion over $T$ frames and $\mathbf{Y}\in\mathbb{R}^{T\times M}$ the corresponding $M$ surface EMG channels. On MIA, $\mathbf{X}\in\mathbb{R}^{T\times J\times3}$ contains the positions of $J$ joints; on Gait120, $\mathbf{X}\in\mathbb{R}^{T\times6}$ contains leg angles. We predict either $\widehat{\mathbf{Y}}=f_{\mathrm{p2e}}(\mathbf{X})$ or $\widehat{\mathbf{X}}=f_{\mathrm{e2p}}(\mathbf{Y})$. In both cases the reference summarizes the clip, while the temporal pathway retains the observed frame sequence. We train on the paired clips without separate labels for the patterns shared across movements and the deviations specific to each individual clip.

\subsection{Stage 1: Joint-Muscle Prototypical VQ-VAE}
\begin{figure*}[t]
\centering
\includegraphics[width=\textwidth]{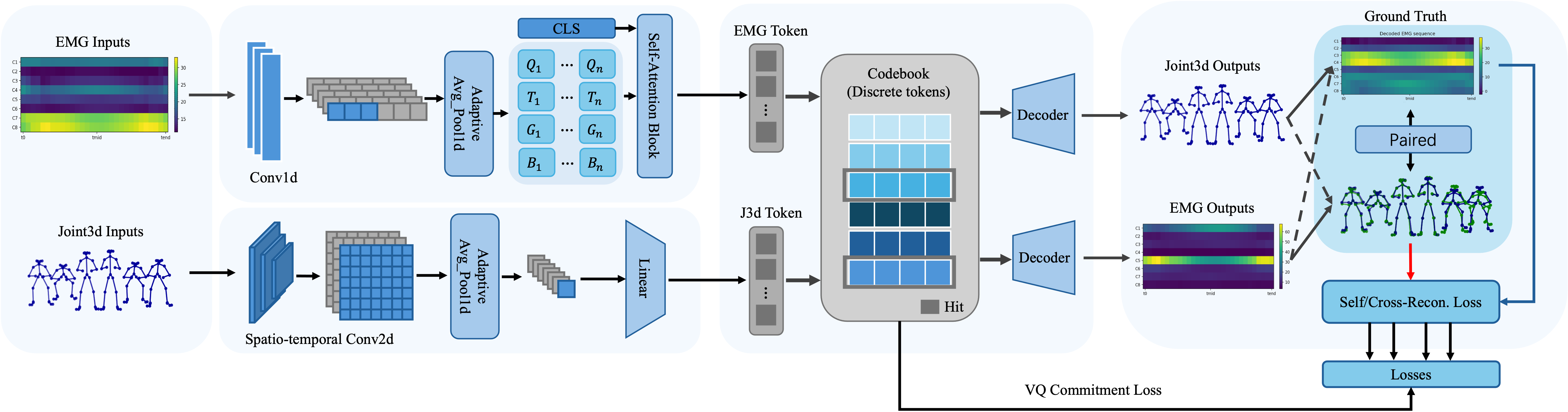}
\caption{Paired VQ-VAE training on MIA. Both encoders query the same codebook. Each decoder reconstructs its target from either modality, providing self- and cross-reconstruction supervision.}
\label{fig:codebook_train}
\end{figure*}

Pose and EMG use separate encoders and decoders but query the same codebook $\mathcal{C}=\{e_k\}_{k=1}^{K}$ (Figure~\ref{fig:codebook_train}). On MIA, the pose encoder applies spatiotemporal convolutions and pools over time and joints; on Gait120, a temporal convolutional encoder processes the six leg angles. The EMG encoder pools over time. Nearest-neighbor lookup maps each latent $z_e$ to a prototype $z_q$. The main configuration uses $K=256$ prototypes of dimension 256 and eight tokens per clip:
\begin{equation}
\mathbf{B}_8=[e_{k_1},e_{k_2},\ldots,e_{k_8}].
\end{equation}
Stage~2 combines the eight prototype vectors in a fixed order to form a reference for each frame.

\paragraph{Paired training objective.}
Self-reconstruction decodes each quantized sequence into its own modality, and cross-reconstruction decodes it into the paired modality. Both use SmoothL1 on normalized targets, with weight 10 for each self-reconstruction term and 5 for each cross-reconstruction term. The commitment term is $\beta\,\mathrm{MSE}(z_e,\operatorname{sg}(z_q))$ in each modality, where $\operatorname{sg}$ stops gradients; $\beta$ is zero for the first 10\% of training and then increases linearly to 1.5. A shared linear action classifier consumes the mean of the tokens; the sum of its four cross-entropy terms (both modalities, before and after quantization) has weight 0.1. Cross-decoding and shared action supervision encourage alignment without forcing paired clips to use identical code indices. Following VQ-VAE \cite{oord2017vqvae}, we use straight-through gradients at lookup and exponential moving average (EMA) code updates. We initialize the codebook by $k$-means. To revive an underused code, we replace its embedding with a latent sampled from training clips.

Training the reference first lets paired reconstruction and action supervision define the codebook before either directional regression objective is applied. In Stage~2 we freeze the pretrained encoder weights and omit the decoders and action head. The codebook can still receive EMA updates during training; the encoder and codebook are fixed at inference.

\subsection{Stage 2: Discrete-Prior Frequency Decomposition}
\paragraph{Feature alignment.}
We describe DPFD using ConvTrans as the temporal backbone (Figure~\ref{fig:main_pipeline}). Its convolutional stem maps the observed clip to one feature $\mathbf{s}_t\in\mathbb{R}^{C_b}$ per frame. DPFD maps this feature to the codebook width, $\mathbf{u}_t=W_c\mathbf{s}_t$. To construct the reference, GPDNet broadcasts the clip's prototype tokens across frames, adds learned token and temporal position embeddings, and aligns the resulting vectors with $W_d$. Let $\mathbf{a}_{t,i}=W_d(e_{k_i}+\mathbf{p}_i+\mathbf{p}_t)$ be the aligned vector for token $i$ at frame $t$, with token and temporal embeddings $\mathbf{p}_i$ and $\mathbf{p}_t$, respectively. We apply layer normalization ($\mathrm{LN}$) to each vector, concatenate the normalized token vectors and project the result back to the codebook width:
\begin{equation}
\mathbf{r}_t=\mathrm{LN}\bigl(W_s[\mathrm{LN}(\mathbf{a}_{t,1});\ldots;\mathrm{LN}(\mathbf{a}_{t,8})]\bigr).
\end{equation}
Here $C_b=126$ follows the ConvTrans stem and $C=256$ follows the codebook width. The prototype content is constant across frames; the temporal position embedding allows the aligned reference $\mathbf{r}_t$ to vary from one frame to the next.

\paragraph{Prior-centered residual.}
DPFD subtracts a learned multiple of the aligned reference from the normalized continuous features and applies an outer normalization:
\begin{equation}
\mathbf{z}^{\mathrm{hi}}_t = \mathrm{LN}\bigl(\mathrm{LN}(\mathbf{u}_t)-\alpha\,\mathbf{r}_t\bigr).
\label{eq:residual}
\end{equation}
The scalar $\alpha$ is sigmoid-parameterized. The residual is projected back to the stem width through $W_o$ and passed through the positional encoder and temporal Transformer, producing $\mathbf{h}^{\mathrm{hi}}_t$. Before the outer normalization, subtracting a temporally constant reference shifts only the mean. Temporal position embeddings allow $\mathbf{r}_t$ to vary across frames; subtraction then changes each Fourier coefficient by the corresponding coefficient of $-\alpha\mathbf{r}_t$. The outer normalization and temporal encoder act on these reference-centered features.

An idealized model illustrates why a learned subtraction scale may be useful. Suppose a temporal representation $\mathbf A=\mathbf H+\mathbf L$ comprises local dynamics $\mathbf H$ and a global component $\mathbf L$. If the reference is $\mathbf B=\mathbf L+\boldsymbol\epsilon$, the residual is
\begin{equation}
\mathbf{R}(\alpha)=\mathbf H+(1-\alpha)\mathbf L-\alpha\boldsymbol\epsilon.
\end{equation}
If $\mathbb E\langle\mathbf L,\boldsymbol\epsilon\rangle=0$, minimizing $\mathbb E\|\mathbf R(\alpha)-\mathbf H\|^2$ gives
\begin{equation}
\alpha^* = \frac{\mathbb E\|\mathbf L\|^2}
{\mathbb E\|\mathbf L\|^2+\mathbb E\|\boldsymbol\epsilon\|^2}.
\end{equation}
The expression explains why a noisier reference warrants less subtraction. GPDNet learns $\alpha$ from the prediction loss without estimating either energy.

\paragraph{Shared reference correction.}
Some global context may still help distinguish outputs that have similar residual features. The correction branch projects the aligned reference through the same $W_o$, then applies its own normalization:
\begin{equation}
\mathbf{z}^{\mathrm{lo}}_t = \mathrm{LN}\bigl(W_o\mathbf{r}_t\bigr).
\end{equation}
The branches share the positional encoder and Transformer rather than learning two independent backbones. After the Transformer, the correction branch normalizes its hidden features to obtain $\mathbf{h}^{\mathrm{lo}}_t$. A learned gain $\gamma$ scales these features before fusion, $\mathbf{h}_t=\mathbf{h}^{\mathrm{hi}}_t+\gamma\mathbf{h}^{\mathrm{lo}}_t$. A directional head maps $\mathbf{h}_t$ to the target at each frame. Sharing the temporal mapping puts both branches in the same feature space, while the gain controls how much correction reaches the predictor.

\paragraph{Prediction objective.}
On MIA, the ConvTrans-based predictor minimizes a time-averaged SmoothL1 loss. Pose2EMG trains on normalized EMG and inverts the normalization for scoring. EMG2Pose subtracts the mid-hip position (joint index 8) from each joint in each frame and multiplies the pose loss by 1,000. On Gait120 the corresponding targets are muscle activity and leg angles, not 3D joint coordinates. We train each directional predictor with its own subtraction scale and correction gain.
 \section{Experiments}
\begin{table*}[t]
\centering
\small
\setlength{\tabcolsep}{4pt}
\newcommand{\gain}[2]{#1\,$\to$\,\textbf{#2}}
\newcommand{\loss}[2]{\textbf{#1}\,$\to$\,#2}
\begin{tabular}{@{}llccccc@{}}
\toprule
 & & & \multicolumn{2}{c}{Shared-pretraining OOD} & \multicolumn{2}{c}{Strict OOD} \\
\cmidrule(lr){4-5}\cmidrule(lr){6-7}
Direction & Backbone & ID & Person & Exercise & Person & Exercise \\
\midrule
\multicolumn{7}{@{}l}{\textbf{MIA}} \\
EMG2Pose (MPJPE, mm) & ConvTrans & \loss{42.31}{47.95} & \gain{103.63}{80.11} & \gain{107.60}{84.83} & \loss{101.24}{101.64} & \gain{106.90}{102.49} \\
 & BiLSTM & \gain{51.76}{50.10} & \gain{100.45}{88.22} & \gain{100.42}{88.77} & \gain{102.61}{101.65} & \gain{104.65}{103.47} \\
 & FConv & \loss{42.71}{43.73} & \gain{100.04}{86.75} & \gain{101.63}{87.96} & \gain{102.79}{101.80} & \gain{104.58}{102.65} \\
\addlinespace[2pt]
Pose2EMG (raw RMSE) & ConvTrans & \gain{10.55}{10.48} & \gain{18.47}{16.06} & \gain{19.94}{17.39} & \gain{20.22}{17.99} & \gain{21.48}{19.63} \\
 & BiLSTM & \loss{10.58}{10.80} & \gain{17.39}{15.90} & \gain{18.61}{17.25} & \gain{18.11}{17.85} & \gain{20.27}{20.20} \\
 & FConv & \loss{10.21}{10.51} & \gain{17.80}{16.00} & \gain{18.96}{17.48} & \gain{18.79}{18.67} & \gain{20.65}{20.33} \\
\midrule
\multicolumn{7}{@{}l}{\textbf{Gait120}} \\
EMG2Angle (RMSE, deg.) & ConvTrans & \gain{7.74}{7.49} & \gain{9.10}{8.69} & \gain{11.22}{9.23} & \gain{8.72}{8.64} & \gain{12.04}{11.93} \\
 & BiLSTM & \gain{7.69}{7.19} & \gain{9.37}{8.75} & \gain{11.21}{9.04} & \gain{9.00}{8.70} & \gain{12.21}{11.83} \\
 & FConv & \gain{7.87}{7.42} & \gain{9.79}{8.78} & \gain{11.35}{9.32} & \gain{9.32}{8.71} & \gain{11.98}{11.96} \\
\addlinespace[2pt]
Angle2EMG (norm. RMSE) & ConvTrans & \loss{0.7305}{0.7338} & \gain{0.7394}{0.7301} & \gain{0.7789}{0.7624} & \gain{0.8094}{0.8077} & \gain{0.8558}{0.8550} \\
 & BiLSTM & \gain{0.7194}{0.7068} & \gain{0.7505}{0.7397} & \gain{0.7853}{0.7611} & \gain{0.8179}{0.8121} & \loss{0.8623}{0.8651} \\
 & FConv & \gain{0.7234}{0.7224} & \gain{0.7624}{0.7440} & \gain{0.7935}{0.7654} & \gain{0.8295}{0.8165} & \loss{0.8757}{0.8764} \\
\bottomrule
\end{tabular}
\caption{Main results on MIA and Gait120. Each cell compares the backbone alone (left) with the same backbone plus GPDNet (right); bold marks the lower error. Under shared OOD, the predictor excludes the target group; under strict OOD, both the predictor and the reference are trained without that group.}
\label{tab:main_matrix}
\end{table*}
 \subsection{Benchmarks and Evaluation Protocols}
\paragraph{Datasets and metrics.}
Muscles in Action (MIA) pairs 25 3D joints with eight surface EMG channels \cite{chiquier2023mia}. We report raw EMG root mean squared error (RMSE) and mean per-joint position error (MPJPE), the mean distance between predicted and recorded joints. On Gait120 \cite{boo2025gait120}, we train separately on 12 EMG channels and six right-leg angles, reporting standardized EMG RMSE and angle RMSE in degrees. Both datasets use 30-frame clips. In-distribution (ID) evaluation tests new clips from known groups. OOD tests held-out people or exercises: MIA averages 10 person or 15 exercise folds; Gait120 uses a fixed split of 84 training, 18 development and 18 test participants for person OOD. For exercise OOD, we average errors across seven held-out exercises.

\paragraph{Shared pretraining.}
Stage~1 learns one reference from paired training clips across all groups; each Stage~2 predictor excludes its target group. This tests reuse of the pretrained reference across downstream splits. On MIA the Stage~2 validation set can serve for both selection and reporting; Gait120 uses development-set selection and separate test scores.

\paragraph{Strict OOD.}
Strict OOD asks whether the reference generalizes when neither stage has seen the target group. We therefore train a separate reference for each outer fold. Normalization, codebook initialization, EMA updates and code revival use source training data. MIA reserves a source participant for inner validation in both stages; Gait120 selects the predictor on the source development split. We evaluate the selected checkpoints on the held-out group. The two protocols thus differ in both the data used to train the reference and the data used to select checkpoints.

\paragraph{Training and baselines.}
MIA Stage~1 uses AdamW \cite{loshchilov2019adamw} (learning rate $10^{-3}$, weight decay $10^{-4}$, batch 256) for 6,000 updates, with 600 steps of warm-up and cosine decay to $6\times10^{-5}$. After 200 unquantized self-reconstruction steps, $k$-means initializes the dictionary from 5,000 training representations, followed by 100 adaptation steps. Paired training uses EMA decay 0.99 and code revival every 200 steps. The shared reference run uses no separate Stage~1 validation set; strict folds use the source-only inner split described above.

We augment three backbones: ConvTrans (Transformer), BiLSTM (bidirectional recurrence) and FConv (temporal convolutions). MIA predictors use AdamW (learning rate and weight decay $10^{-4}$, batch 64), cosine decay to $8\times10^{-6}$ and norm clipping at 1.0. Eight-token predictors train for 20,000 updates on MIA ID, 10,000 on MIA OOD and 3,200 on Gait120. Strict MIA BiLSTM and FConv share source splits, reference and budget; Gait120 pairs share inputs, splits, normalization and budget.

The MIA ConvTrans baseline uses a subject-specific scalar (Cond) for ID and shared OOD, and a constant scalar (NoCond) with source-only selection for strict OOD. For ID results, we aggregate errors separately for each backbone using its original scoring rule. For MIA ID and shared-OOD pose prediction, we rescore both ConvTrans models relative to the mid-hip; for BiLSTM and FConv, we retain the original scores and convert pose errors from meters to millimeters.

\subsection{Main Results}

\begin{figure}[t]
\centering
\includegraphics[width=\linewidth]{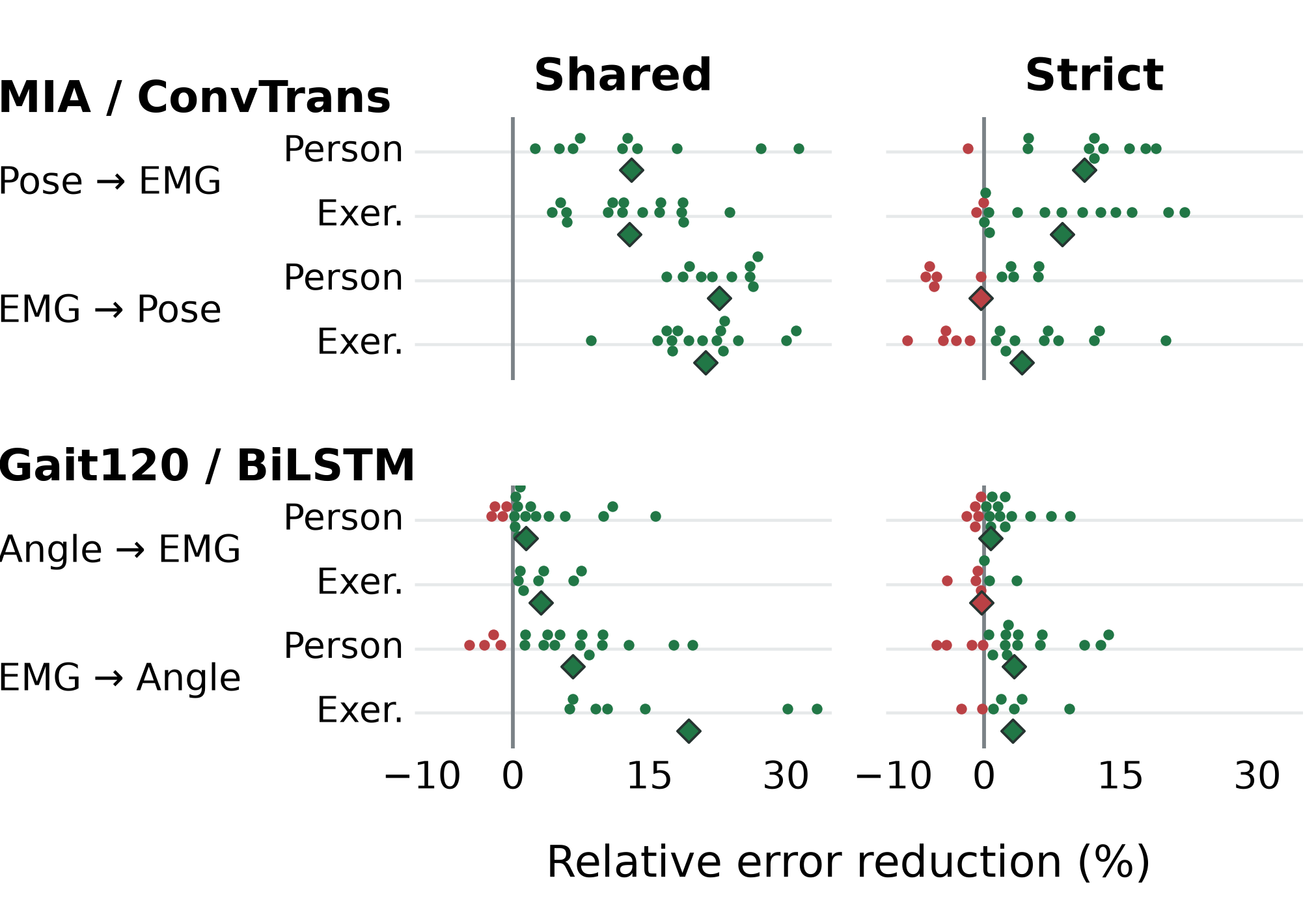}
\caption{Adding GPDNet: green indicates lower error, red higher. Dots are held-out folds; for Gait120 person OOD they are participants in one test split. Diamonds show relative reduction in mean fold error (pooled test RMSE for that split).}
\label{fig:strict_holdouts}
\end{figure}

\paragraph{Shared pretraining.}
Under shared pretraining, adding GPDNet lowers error in all 24 OOD comparisons (Table~\ref{tab:main_matrix}). MIA EMG2Pose error falls by 11.6--22.7\% across backbones and holdouts; Gait120 cross-exercise angle RMSE falls by 17.8--19.3\%. On MIA, adding GPDNet to ConvTrans lowers error in both directions for every held-out participant and exercise (Figure~\ref{fig:strict_holdouts}, left). Pose2EMG RMSE barely changes on ID (10.55 to 10.48) but drops from 18.47 to 16.06 across people and 19.94 to 17.39 across exercises. The corresponding ID gains are less consistent: error falls in two of six comparisons on MIA and five of six on Gait120.

\paragraph{Strict generalization.}
Under strict OOD, adding GPDNet lowers error in 11 of 12 comparisons on MIA and 10 of 12 on Gait120. On MIA, ConvTrans Pose2EMG error falls for 9 of 10 people and 13 of 15 exercises (11.0\% and 8.6\% lower mean RMSE). For EMG2Pose, error falls for only five participants, and mean MPJPE rises slightly. Gait120 BiLSTM angle prediction improves for 14 of 18 test participants and 5 of 7 exercises (3.30\% and 3.11\% lower RMSE), but EMG prediction improves for only 3 of 7 exercises (Figure~\ref{fig:strict_holdouts}, right).

\paragraph{Variation across repeats.}
With fixed per-fold Stage~1 initializations and a shorter Stage~2 schedule, three strict MIA ConvTrans+DPFD seeds give MPJPE of $102.03\pm0.41$ mm across people and $101.49\pm0.38$ mm across exercises. Pose2EMG RMSE is $17.96\pm0.11$ and $19.79\pm0.04$, respectively (mean and sample SD of seed-wise fold means).

\subsection{Ablations of the Internal Predictor}
Under MIA shared pretraining, we first vary the codebook while holding DPFD fixed, then compare ways to fuse the same learned reference with the predictor (Tables~\ref{tab:prior_ablation} and~\ref{tab:fusion_ablation}).

\begin{table}[t]
\centering
\small
\setlength{\tabcolsep}{2pt}
\begin{tabular}{lrrrrrr}
\toprule
& \multicolumn{3}{c}{Pose2EMG RMSE} & \multicolumn{3}{c}{EMG2Pose MPJPE (m)} \\
\cmidrule(lr){2-4}\cmidrule(lr){5-7}
Prior & ID & Person & Exer. & ID & Person & Exer. \\
\midrule
Zero codebook & 13.96 & 18.08 & 20.31 & 0.096 & 0.108 & 0.114 \\
Random codebook & 10.51 & 17.62 & 19.15 & \textbf{0.048} & 0.098 & 0.099 \\
Learned prior & \textbf{10.48} & \textbf{16.06} & \textbf{17.39} & \textbf{0.048} & \textbf{0.080} & \textbf{0.084} \\
\bottomrule
\end{tabular}
\caption{Prior controls with the same DPFD architecture.}
\label{tab:prior_ablation}
\end{table}

\paragraph{Does the learned prior carry useful information?}
Retraining the predictor with each codebook favors learned codes over both controls in all four OOD conditions. Exercise-OOD EMG2Pose error falls from 0.114 m with zero codes and 0.099 m with random codes to 0.084 m with learned codes. On ID, random and learned codes give the same pose error to three decimal places; the learned reference distinguishes itself on held-out people and exercises.

\begin{table}[t]
\centering
\small
\setlength{\tabcolsep}{2pt}
\begin{tabular}{lrrrrrr}
\toprule
& \multicolumn{3}{c}{Pose2EMG RMSE} & \multicolumn{3}{c}{EMG2Pose MPJPE (m)} \\
\cmidrule(lr){2-4}\cmidrule(lr){5-7}
Fusion & ID & Person & Exer. & ID & Person & Exer. \\
\midrule
Direct prior bias & \textbf{10.38} & 16.25 & 17.65 & \textbf{0.044} & 0.098 & 0.102 \\
High-pass + FiLM & 10.43 & 16.19 & 17.55 & 0.046 & 0.088 & 0.091 \\
Independent MLP & 10.46 & 16.27 & 17.41 & 0.047 & 0.088 & 0.090 \\
Shared DPFD & 10.48 & \textbf{16.06} & \textbf{17.39} & 0.048 & \textbf{0.080} & \textbf{0.084} \\
\bottomrule
\end{tabular}
\caption{Fusion with the same eight-token reference design.}
\label{tab:fusion_ablation}
\end{table}

\paragraph{How should the predictor use the reference?}
We compare direct bias, feature-wise modulation (FiLM; \citealp{perez2018film}), an independent correction multilayer perceptron (MLP) and shared DPFD. On ID, switching from direct bias to DPFD raises EMG RMSE from 10.38 to 10.48 and pose MPJPE from 0.044 to 0.048 m. DPFD leads on all four harder OOD conditions, reducing pose error by 18.8\% across people and 17.4\% across exercises relative to direct bias. For exercise-OOD EMG, the independent correction comes close to shared DPFD (17.41 vs.\ 17.39 RMSE).

With shorter training and a fixed reference, DPFD yields lower pose error than direct bias on all three splits. MPJPE (mean $\pm$ SD over three runs, in mm) is $61.91\pm0.38$ vs.\ $69.56\pm0.31$ on ID, $81.76\pm0.28$ vs.\ $97.94\pm0.23$ across people and $83.41\pm0.15$ vs.\ $99.56\pm0.44$ across exercises. We average OOD errors across folds before comparing runs. EMG RMSE is $15.83\pm0.05$ vs.\ $15.86\pm0.06$ across people and $17.22\pm0.05$ vs.\ $17.35\pm0.09$ across exercises.

\paragraph{Training the reference before the predictor.}
Paired pretraining learns a reference before either directional loss shapes it. In an EMG2Pose pilot, staged training beats joint training from scratch on ID (63.05 vs.\ 67.75 mm) and Subject0 (76.01 vs.\ 90.00 mm). Starting both stages together thus differs from refining a pretrained reference: joint refinement after pretraining can further reduce pose error.

\paragraph{Sensitivity to feature width.}
In separate ID width comparisons, reducing $C$ from 256 to 128 raises MPJPE from 63.05 to 64.55 mm; reducing $C_b$ from 126 to 94 raises it from 62.24 to 63.37 mm. On Subject0, reducing $C$ from 256 to 128 raises MPJPE from 76.01 to 78.45 mm.

\paragraph{How many tokens are useful?}
On MIA shared-pretraining OOD, eight tokens give the lowest pose error on both ConvTrans and BiLSTM. From one to eight tokens, root-relative cross-person MPJPE falls from 90.90 to 80.11 mm and from 93.09 to 89.13 mm, respectively. For EMG prediction, one token gives the lowest RMSE on both holdouts for both backbones. We use eight for their stronger motion recovery.

\subsection{Reference and Dynamics Diagnostics}
On 256 validation clips the two encoders together use 246 of 256 prototypes, and paired pose and EMG tokens select the same index at 1.2\% of positions. EMG codes carry action information: normalized mutual information with the action label averages 0.857 across token positions (normalized by the smaller entropy). The eight-token reconstructions are smoother than the recordings: the share of total spectral power in bins 7--15 falls from 0.0967\% to 0.0391\% for pose and from 0.7654\% to 0.1824\% for EMG.

\paragraph{Spectral contribution of the reference.}
We analyze Subject0 and ElbowPunch under strict OOD in both directions. For each 30-frame window, we separate the temporal mean (bin $0$), low frequencies (bins $1$--$6$) and high frequencies (bins $7$--$15$). The temporal mean accounts for 99.78--99.99\% of the output correction's power. At fixed weights, disabling subtraction in Eq.~\eqref{eq:residual} raises prediction error by 2.02--39.60\% across the four comparisons; removing the final correction improves three. Relative to matched-budget ConvTrans, GPDNet lowers high-band RMSE of the prediction residual (prediction minus recording) by 0.48--3.85\% across the four comparisons. For EMG2Pose, high-band RMSE falls from 15.30 to 15.10 mm on Subject0 and from 11.93 to 11.47 mm on ElbowPunch. High-band amplitudes also shrink, and correlations with the recordings do not consistently improve. Lower high-frequency error alone does not establish more accurate timing of rapid movements.

\begin{figure}[t]
\centering
\includegraphics[width=\linewidth]{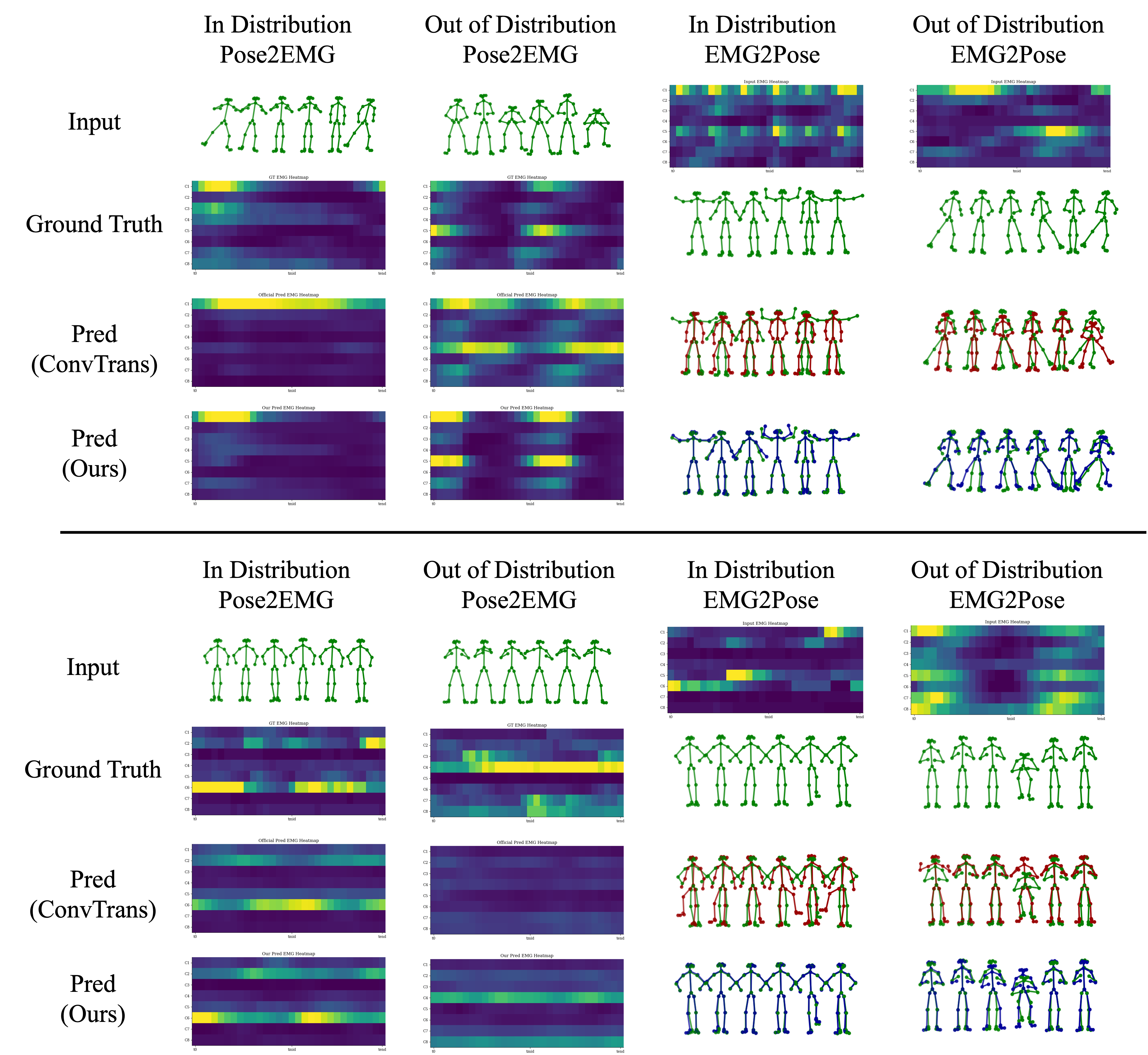}
\caption{Each group shows ID and person-OOD examples from the original evaluation. Left: Pose2EMG heatmaps. Right: EMG2Pose trajectories, with the recorded pose in green, ConvTrans in red, and GPDNet in blue.}
\label{fig:qualitative_comparison}
\end{figure}

\paragraph{What errors remain at the frame level?}
Figure~\ref{fig:qualitative_comparison} illustrates the differences that a clip-averaged score can hide. In the lower-right person-OOD example, the recorded knees bend and the hips drop at the fourth displayed pose. ConvTrans keeps the legs nearly straight; GPDNet follows the bend but underestimates its depth. For each clip, we compute the temporal standard deviation of each joint coordinate, then average over coordinates. Across 18 ID and 15 person-OOD pose clips, the ratio of predicted to recorded variation averages 0.725 for GPDNet and 1.014 for ConvTrans. On these clips, GPDNet thus predicts 27.5\% less variation than recorded, even when it follows the change in posture.

Across 14 ID and 18 person-OOD EMG clips, GPDNet brings the predicted-to-recorded peak activation ratio closer to one (1.157 vs.\ 1.505 for ConvTrans). To compare bursts with quiet periods, we group frames by recorded activation within each clip: at or above the 70th percentile versus at or below the 30th. The ratio of mean frame errors in these groups, averaged over clips, is 1.636 for GPDNet and 1.567 for ConvTrans. Both predictors thus make larger errors during bursts, even as GPDNet reduces peak overshoot.

\paragraph{Reference reliability.}
On strict person-OOD, we flag clips that Stage~1 reconstructs poorly. Each fold uses the 90th percentile of input reconstruction error on its inner validation set. This flags 529 of 4,777 pose-input clips (11.1\%) and 1,118 of 4,777 EMG-input clips (23.4\%). Averaging over flagged clips, DPFD lowers Pose2EMG RMSE from 28.47 with direct Stage~1 cross-decoding to 26.74. For EMG2Pose, mean clip MPJPE is 126.61 mm for direct cross-decoding, 114.32 mm for DPFD and 112.72 mm for ConvTrans. In both directions, the frame features help recover information that the flagged reference alone misses.

\subsection{Additional Analyses}
\paragraph{Error tails across temporal backbones.}
For both MIA shared-pretraining holdouts, we score the same 4,777 EMG2Pose clips in root-relative coordinates (NoCond ConvTrans). For each model, we average its 239 lowest and its 239 highest clip errors separately.

\begin{table}[t]
\centering
\small
\setlength{\tabcolsep}{2pt}
\begin{tabular}{llcc}
\toprule
Backbone & Holdout & Best 5\% & Worst 5\% \\
\midrule
ConvTrans & Person   & 52.39 $\to$ 43.69 & 185.36 $\to$ 145.89 \\
          & Exercise & 50.53 $\to$ 44.43 & 194.13 $\to$ 152.47 \\
FConv     & Person   & 53.44 $\to$ 44.59 & 175.07 $\to$ 167.57 \\
          & Exercise & 53.93 $\to$ 45.82 & 185.66 $\to$ 163.11 \\
BiLSTM    & Person   & 56.08 $\to$ 44.71 & 172.83 $\to$ 165.93 \\
          & Exercise & 53.33 $\to$ 44.69 & 186.19 $\to$ 163.39 \\
\bottomrule
\end{tabular}
\caption{EMG2Pose tail MPJPE (mm) before and after adding GPDNet, ranked separately for each model.}
\label{tab:backbone_tails}
\end{table}

All 12 tail means decrease (Table~\ref{tab:backbone_tails}). ConvTrans worst-tail MPJPE falls by 21.3\% across people and 21.5\% across exercises; the person-OOD reduction is about 4\% for FConv and BiLSTM. Taking the 239 hardest clips under bare ConvTrans and scoring those same clips with GPDNet, mean MPJPE falls from 185.36 to 127.37 mm across people and from 194.13 to 137.42 mm across exercises.

\paragraph{Discrete and continuous references.}
Across strict MIA folds, discrete priors give lower pose error than continuous priors (101.64 vs.\ 103.10 mm across people; 102.49 vs.\ 103.98 mm across exercises). Continuous priors give lower EMG RMSE (17.62 vs.\ 17.99 and 19.56 vs.\ 19.63). These runs differ in training budgets and codebook updates. In a pilot with matched pretraining budgets and inner validation, both priors outperform a width-adjusted no-prior predictor on ElbowPunch (65.38 and 65.17 vs.\ 68.91 mm), but neither does on Subject0 (87.83 and 90.93 vs.\ 87.36 mm). Random codes test whether prototype content matters; a continuous reference tests whether quantization matters.

\paragraph{Reuse with frozen backbones.}
On strict MIA, we freeze ConvTrans or BiLSTM and train a source-calibrated output adapter using backbone features and fold-specific tokens (three seeds per fold). Learned codes beat equally sized zero- and random-code adapters in all eight conditions. ConvTrans person-OOD EMG RMSE falls 10.06\% relative to the stronger control, with gains over both in all 10 folds. At the output, FiLM leads in six conditions, shared correction in one and direct bias in one. Learned reference content remains useful with a frozen backbone, even though the preferred fusion changes with the point of insertion.

\paragraph{Inference cost.}
For EMG2Pose, ConvTrans and GPDNet use 4.763M and 10.934M active parameters and take 2.50 and 6.88 ms per clip. Pose2EMG uses 4.830M and 10.421M parameters and takes 2.57 and 6.55 ms. Times are medians of 200 forward passes after 40 warm-ups (RTX 3090, FP32, batch one), including reference extraction and both branches but excluding preprocessing and transfer. Counts include the input-side encoder, count shared weights once and exclude the separate 256~KiB EMA codebook buffer. Most of the parameter increase comes from the input-side encoder rather than the change from one token to eight.

\section{Discussion and Conclusion}
Paired training lets GPDNet use information from both motion and muscle activity even when only one signal is observed at inference. The benefit extends beyond a particular temporal architecture or motion representation: a shared reference lowers held-out error for all three backbones on both whole-body positions and leg-angle data. How the predictor uses the reference also matters. With the same pretrained reference on MIA, centering features on the reference yields lower held-out pose error than adding it as a bias, a result reproduced across three predictor seeds. Under strict evaluation, ConvTrans with GPDNet also predicts muscle activity more accurately for most held-out MIA people and exercises.

The distinction between context and detail also matters for interpretation. A predictor can follow a change in posture more closely while underestimating its amplitude, or reduce peak EMG overshoot while still missing a burst. Reference-guided prediction should therefore be evaluated on excursion and timing as well as average error. A natural next test is whether input-side reconstruction error can guide a clip-specific correction when the observed movement is poorly represented by the learned prototypes.
 
\section*{Acknowledgments}
This work was supported by the National Natural Science Foundation of China under Grant 62406039.
Tengwei Li conducted this research during his internship at Pixel Field Pte. Ltd.

\bibliography{references}
\end{document}